%% file: main.tex
\documentclass[conference]{IEEEtran}
\usepackage{times}

\usepackage[numbers]{natbib}
\usepackage{multicol}
\usepackage[bookmarks=true]{hyperref}
\usepackage[printonlyused]{acronym}

\usepackage{xcolor}
\usepackage{amsmath}
\usepackage{amssymb}
\usepackage{graphicx}

\acrodef{sahlmap}[SahlMap]{Scene-Aware Humanoid Locomotion Map}

\begin{document}

\title{3D Value Maps from Human Demonstrations for Learning Scene-Aware Humanoid Locomotion}

\author{\authorblockN{Beichen Wang, Chujiang Wu, Yuen-Hei Yeung, Tong Xu, and Xuesu Xiao}
\authorblockA{George Mason University}}



%

\maketitle

\begingroup
\renewcommand{\thefootnote}{}
\footnotetext{Correspondence to: bwang25@gmu.edu}
\endgroup

\begin{abstract}
\input{sections/0_abstract}
\end{abstract}

\IEEEpeerreviewmaketitle

\section{Introduction}
\label{sec:intro}
\input{sections/1_introduction}

\section{Related Work}
\label{sec:related_work}
\input{sections/2_related_work}

\section{Method}
\label{sec:method}
\input{sections/3_method}

\section{Hypotheses and Evaluation Plan}
\label{sec:experiments}
\input{sections/4_experiments}


\bibliographystyle{unsrtnat}
\bibliography{references}

\end{document}

%% file: sections/0_abstract.tex
Learning scene-aware humanoid locomotion from human demonstrations requires simultaneously preserving spatial relations and bridging morphological variations across diverse demonstrators and target humanoids. Existing methods, such as motion retargeting, attempt to transfer demonstrator intent by enforcing human-to-humanoid posture similarity, which often leads to geometric inconsistencies due to differences in body sizes and proportions. In this work we introduce \ac{sahlmap}, a set of differentiable 3D value maps computed from a human demonstration and scene geometry. By expressing demonstrator intent as 3D scene-space objectives, \ac{sahlmap} guides humanoids of diverse embodiment without joint-level posture matching. \ac{sahlmap} comprises three complementary components: a guidance map capturing the demonstrator's spatial progression, a repulsion map penalizing proximity to scene obstacles, and an attraction map encouraging physical contacts at demonstrated interaction surfaces. To connect these maps to any pretrained whole-body controller, we train a lightweight, map-conditioned motion sampling adapter. The adapter predicts initializations for an embodiment-specific latent motion prior, refines them via multi-round sampling scored by map queries on the robot’s body surface, and feeds the resulting reference motions to the controller’s interface. Preliminary simulation results on a Unitree G1 show that \ac{sahlmap} and the motion sampling adapter achieve promising task success using the SONIC controller in environments involving obstacles and contacts.

%% file: sections/1_introduction.tex
Recent breakthroughs in scene-agnostic whole-body controllers, such as SONIC~\cite{sonic}, are largely driven by learning from human demonstrations, which typically assumes that joint-level kinematics are the core information to transfer via retargeting. However, extending this paradigm to scene-aware tasks remains challenging because such tasks require not only preserving the demonstrator's spatial progression, but also maintaining safe spatial relations with surrounding scene geometry and establishing momentary physical contacts at interaction surfaces. Even when incorporating interaction- or contact-aware terms~\cite{omniretarget}, retargeting still relies on joint-level relations measured from the demonstrator, inevitably leaving clearance unguaranteed when body proportions differ across diverse demonstrators and target humanoids~\cite{mtc}. For instance, requiring a taller humanoid to lean forward at the same angle as the human leaves insufficient clearance, causing a collision with a low overhead beam (Fig.~\ref{fig:results}b).

\begin{figure}[t]
\centering
\includegraphics[width=\columnwidth]{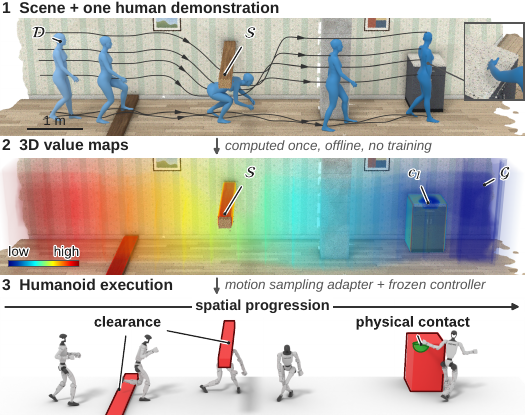}
\caption{Overview. (1) One human demonstration $\mathcal{D}$ among obstacles $\mathcal{S}$; lines trace body points (inset: the hand on interaction surface $c_1$). (2) \ac{sahlmap}, computed once, offline: guidance (volume), repulsion (red, at obstacles) and attraction (dark blue, at $c_1$) maps; $\mathcal{G}$: goal region. (3) A motion sampling adapter turns the maps into reference motions for a frozen controller (Unitree G1, simulation).}
\label{fig:teaser}
\end{figure}

\begin{figure*}[t]
\centering
\includegraphics[width=\textwidth]{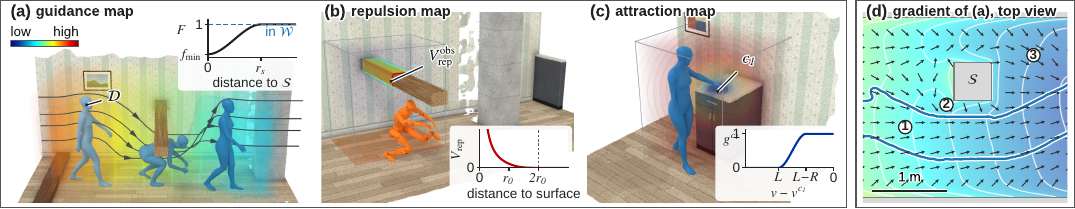}
\caption{The three maps of \ac{sahlmap} (blue: low, red: high): (a) guidance map at a low beam, with the demonstrator's body-point paths; (b) repulsion map; (c) attraction map at an interaction surface $c_1$. (d) Gradient of the map in (a), top view: $-\nabla V_{\mathrm{gui}}$ follows $\mathcal{W}$ (1), returns to it (2), or heads to $\mathcal{G}$ (3).}
\label{fig:maps}
\end{figure*}

We build on a different premise: the core information to transfer from a human demonstration lies in spatial associations defined within the 3D scene rather than joint-level kinematics. To encode these associations, we introduce \ac{sahlmap} (Fig.~\ref{fig:teaser}), which comprises three differentiable 3D value maps: (i) a guidance map derived from the demonstrator's movement direction and volumetric occupancy to drive spatial progression, (ii) a repulsion map emanating from obstacle surfaces to ensure clearance, and (iii) an attraction map guiding toward demonstrated interaction surfaces to establish momentary physical contacts. Parameterized over 3D space rather than a body-specific joint space, these maps capture the underlying demonstrator intent while discarding the demonstrator's joint postures and fixed temporal pacing. Requiring no training and computed only once per demonstration, \ac{sahlmap} is directly reusable for rollouts across diverse humanoid embodiments.

Instead of training new locomotion policies from scratch to bridge these value maps to humanoid motions, we build on any off-the-shelf pretrained whole-body controller and pair it with a frozen, sampling-based latent motion prior trained solely on kinematic motion trajectories. To steer sampling from this prior toward \ac{sahlmap}'s 3D scene-space objectives, we introduce a lightweight, embodiment-specific motion sampling adapter. Without collecting scene-paired robot data, we train only this adapter via self-supervised learning while keeping both the motion prior and whole-body controller frozen. The adapter queries \ac{sahlmap} on the robot's body surface to predict latent initializations and refines sampled candidates via multi-round sampling that retains the lowest-cost candidates under the map-based objective. Decoding the refined latents through the prior produces reference motions for the controller's interface, enabling deployment across diverse embodiments without human-to-humanoid correspondence.

%% file: sections/2_related_work.tex
\noindent\textbf{Motion-based whole-body control.}
Pretrained whole-body controllers track a wide range of reference motions~\cite{sonic,beyondmimic}, and kinematic retargeting supplies such references from human demonstrations~\cite{gmr}.
Scene-aware extensions keep this interface and add scene terms: interaction meshes that preserve body--object--terrain relations~\cite{omniretarget}, retargeting that enforces robot--scene clearance~\cite{mtcsamr}, joint reconstruction of humans and scenes from video~\cite{videomimic}, and large-scale capture with scenes rescaled to the robot~\cite{passage}.
What is transferred remains the demonstrator's joint-level motion, so scene relations stay anchored to the demonstrator's body and retargeting must be re-solved for every embodiment.
At the opposite end, waypoints learned from human walking transfer to a humanoid without robot data~\cite{egonav} but carry only the path, not the whole-body interaction with the scene, while demonstration-free perceptive policies leave such behavior to reward design~\cite{gallant}.

\noindent\textbf{Value maps for robotics.}
Rather than prescribing a motion, value and cost maps specify what a motion should achieve.
Inverse reinforcement learning recovers cost functions from many demonstrations~\cite{ziebart2008}, fast-marching learning folds kinesthetically taught paths into a planner's field~\cite{gomez2012}, and VoxPoser composes 3D value maps from language as objectives for manipulation planning~\cite{voxposer}.
For humanoids, objectives derived from human demonstrations have taken the form of optimality criteria identified by inverse optimal control~\cite{mombaur2010,clever2018} or style rewards from adversarial motion priors~\cite{amp}, defined over states shared by the demonstrator and the robot---planar paths, template models, or the robot's own motion.
\ac{sahlmap} is a value map for humanoid whole-body motion: it is computed, without learning, from a single demonstration and its scene, and is defined in scene space, where each robot queries it on its own body surface.

\noindent\textbf{Motion priors and guided sampling.}
Objectives must still be turned into motion on a specific robot.
Guided diffusion steers a learned humanoid motion model with task-specific cost functions at test time~\cite{beyondmimic}; noise-space trajectory optimization shapes the output of a frozen motion prior under scene and contact objectives~\cite{higennto}; and latent motion priors expose a compact action space for planning and reinforcement learning~\cite{mvae}.
In these methods the objectives are written by hand for each task, and test-time optimization starts from scratch for every query.
Interface-level adapters that modify only the reference of a frozen tracker have so far been used for compliant motion tracking~\cite{ila}.

%% file: sections/3_method.tex
\subsection{Problem Formulation}

We consider a static 3D environment consisting of scene geometry $\mathcal{S}$ that the body must avoid, with the supporting ground excluded. In this environment, a whole-body human demonstration $\mathcal{D}$ traverses the space, momentarily contacts a set of non-ground interaction surfaces $\mathcal{C} = \{c_k\}_{k=1}^N$ separate from $\mathcal{S}$, and ends within a goal region $\mathcal{G}$ defined by a horizontal neighborhood around the demonstrator's terminal position. For a target humanoid embodiment $e$, the problem is to find a mapping from $(\mathcal{D}, \mathcal{S}, \mathcal{C})$ to an executed whole-body trajectory $\tau^e=\{x_t^e\}_{t=1}^{T_e}$ (with unconstrained duration $T_e$) starting from the initial position, evaluated by three criteria below. $\tau^e$ succeeds if it simultaneously satisfies:
\begin{equation}
\begin{aligned}
&\text{(i) goal reaching:}\quad \exists\, t:\; p\big(x^{e}_{t}\big)\in\mathcal{G},\\
&\text{(ii) clearance:}\quad \forall\, t:\; \mathcal{B}^{e}\big(x^{e}_{t}\big)\cap\mathcal{S}=\emptyset,\\
&\text{(iii) contact:}\quad \forall\, k,\ \exists\, t:\; \mathcal{B}^{e}\big(x^{e}_{t}\big)\cap c_k\neq\emptyset,
\label{eq:problem}
\end{aligned}
\end{equation}
where $x^e_t$ denotes the state of humanoid $e$ at frame $t$, $\mathcal{B}^e(x)$ is the 3D volume occupied by its body in state $x$, and $p(x)$ is the pelvis position.

To solve this problem, we extract the demonstrator's spatial intent into 3D value maps which guide policy learning for whole-body control.

\subsection{\ac{sahlmap}}

To express demonstrator intent as 3D scene-space objectives, \ac{sahlmap} is constructed offline from $(\mathcal{D},\mathcal{S},\mathcal{C})$ as three 3D value maps: guidance map, repulsion map, and attraction map (Fig.~\ref{fig:maps}). These three maps correspond directly to criteria~(i)--(iii) in Eq.~\eqref{eq:problem}: the guidance map directs progression along the demonstrated passage toward $\mathcal{G}$, the repulsion map penalizes proximity to obstacles $\mathcal{S}$, and per-surface attraction maps guide end-effectors toward contact surfaces in $\mathcal{C}$. These maps replace the discrete event-level feedback in Eq.~\eqref{eq:problem} with dense, continuous values across 3D space, where lower values indicate closer alignment with the demonstrated behavior. \ac{sahlmap} thereby formulates scene-aware humanoid locomotion policy learning from a discrete constraint satisfaction problem in Eq.~\eqref{eq:problem} as a continuous optimization problem over each humanoid's own motion, which we solve in Section~\ref{sec:policy}.

\begin{figure*}[t]
\centering
\includegraphics[width=\textwidth]{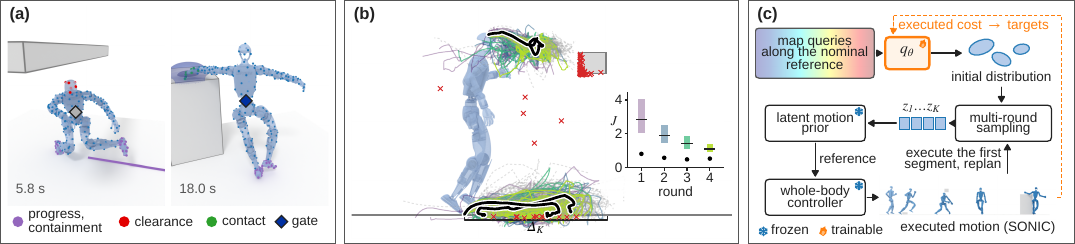}
\caption{Motion sampling adapter. (a) Map queries at body-surface points score a decoded reference. (b) Head and toe traces of candidates over one horizon $\Delta_K$, colored by round (inset: $J$ per round): later rounds concentrate; \textcolor{gray}{gray}: discarded (\textcolor[HTML]{D62728}{$\times$}: first collision); \textbf{black}: selected. (c) Only $q_\theta$ is trainable.}
\label{fig:adapter}
\end{figure*}

\subsubsection{Guidance Map}
From $\mathcal{D}$, we extract the demonstrator's swept volume $\mathcal{W} \subset \mathbb{R}^3$ toward $\mathcal{G}$. To encourage traversal along $\mathcal{W}$, we define an isotropic speed field $F(y)$ over free space:
\begin{equation}
\label{eq:speed_field}
F(y) = \begin{cases}
1, & y \in \mathcal{W}, \\[3pt]
f_{\min} + (1-f_{\min})\,\psi\!\left(\dfrac{\mathrm{dist}(y, \mathcal{S})}{r_s}\right), & y \notin \mathcal{W},
\end{cases}
\end{equation}
where $f_{\min} \in (0, 1)$ sets the minimum boundary speed, $r_s > 0$ is the speed-attenuation bandwidth around $\mathcal{S}$, and $\psi(u)$ is the smoothstep function. The guidance map $V_{\mathrm{gui}}(y)$ is then computed as the minimum travel cost from a point $y \in \mathbb{R}^3$ to $\mathcal{G}$ through free space:
\begin{equation}
V_{\mathrm{gui}}(y) = \min_{\gamma:\,y\to\mathcal{G}}\int_{\gamma}\frac{ds}{F(\gamma(s))}.
\nonumber
\end{equation}
In practice, we compute $V_{\mathrm{gui}}(y)$ offline via the fast marching method by solving the equivalent Eikonal equation:
\begin{equation}
\lVert\nabla V_{\mathrm{gui}}(y)\rVert\,F(y) = 1,\qquad V_{\mathrm{gui}}=0\ \ \text{on }\mathcal{G}.
\nonumber
\end{equation} 
The descent direction $-\nabla V_{\mathrm{gui}}(y)$ reflects three spatial behaviors encoded in the map (Fig.~\ref{fig:maps}d): inside $\mathcal{W}$, it progresses along the demonstrated passage; outside $\mathcal{W}$ near $\mathcal{S}$, it pulls back toward $\mathcal{W}$ to avoid tight or obstructed detours around $\mathcal{S}$; and in open space far from $\mathcal{S}$, it reduces to the shortest path to $\mathcal{G}$ without forcing the robot back onto the demonstrated trajectory. From this formulation, the map has its unique global minimum on $\mathcal{G}$ and contains no spurious local minima, so following $-\nabla V_{\mathrm{gui}}$ from any free-space point reaches the goal $\mathcal{G}$, making it a dense surrogate for Eq.~\eqref{eq:problem}(i).

\subsubsection{Repulsion Map}
We construct one repulsion map for each surface class in the environment, evaluated at any 3D point $y \in \mathbb{R}^3$: $V_{\mathrm{rep}}^{\text{obs}}(y)$ for the general obstacles $\mathcal{S}$, $V_{\mathrm{rep}}^{\mathrm{gnd}}(y)$ for the supporting ground, and $V_{\mathrm{rep}}^{c_k}(y)$ for each interaction surface $c_k \in \mathcal{C}$. Each map integrates the distance-dependent repulsive contribution of every surface area element $dA(q)$ at point $q$:
\begin{equation}
\label{eq:repulsion}
V_{\mathrm{rep}}(y) = \frac{1}{2\pi}\int_{\partial\mathcal{S}}\frac{\psi\big((2r_{0}-\lVert y-q\rVert)/r_{0}\big)}{\lVert y-q\rVert^{3}}\,dA(q),
\end{equation}
where $\lVert y-q\rVert$ is the Euclidean distance between $y$ and $q$, $\psi(\cdot)$ is the clamped smoothstep function defined in Eq.~\eqref{eq:speed_field}, and $r_0$ controls the effective repulsion range. By construction, each map pushes $y$ away from its surface, approaches infinity upon contact, and vanishes beyond $2r_0$. 

Each repulsion map acts on a specific subset of body parts: $V_{\mathrm{rep}}^{\text{obs}}$ enforces clearance from $\mathcal{S}$ for the entire body, $V_{\mathrm{rep}}^{\mathrm{gnd}}$ and $V_{\mathrm{rep}}^{c_k}$ prevent collisions for non-foot and non-contacting body parts, respectively. 

\subsubsection{Attraction Map}
To draw designated body parts into contact with each interaction surface $c_k$, \ac{sahlmap} encodes both where the contact is made and when along the route it is due. For the former, we construct a dense attraction map using a Huber penalty $H_\delta$ of the point-to-surface distance, where $\delta > 0$ is the distance threshold separating the linear and quadratic regimes:
\begin{equation}
V_{\mathrm{att}}^{c_k}(y)=H_{\delta}\big(\mathrm{dist}(y,c_k)\big).
\nonumber
\end{equation}
The Huber penalty is defined as
\begin{equation}
\label{eq:huber}
H_\delta(d) = \begin{cases}
\frac{1}{2} d^2, & \text{if } d \le \delta, \\[4pt]
\delta\left(d - \frac{1}{2}\delta\right), & \text{otherwise}.
\end{cases}
\end{equation}
This definition supplies constant-magnitude gradients at long range for steady approach and transitions to a smooth quadratic bowl near $c_k$ for precise contact alignment. For the latter, we measure remaining route progress to the contact event as $v - v^{c_k}$ using two queries of $V_{\mathrm{gui}}$: $v^{c_k}$ at the demonstrator's pelvis when contact with $c_k$ begins, and $v$ at a candidate pelvis position. We pass this difference through a smooth progress gate $g^{c_k}(v) \in [0, 1]$:
\begin{equation}
\label{eq:gate}
g^{c_k}(v)=\psi\Big(\frac{L - (v - v^{c_k})}{R}\Big),
\end{equation}
where $L > 0$ is the lead distance at which attraction begins to activate, and $R \in (0, L]$ is the ramp bandwidth. As the remaining progress $v - v^{c_k}$ decreases from $L$ to $L - R$, $g^{c_k}(v)$ increases smoothly from $0$ to $1$.

All map components are computed offline. For our preliminary experiments, we set $f_{\min} = 0.1$, $r_s = 0.30\,\mathrm{m}$, and $\psi(u) = 3u^2 - 2u^3$ with $u$ clamped to $[0, 1]$ in Eq.~\eqref{eq:speed_field}; $r_0 = 0.05\,\mathrm{m}$ in Eq.~\eqref{eq:repulsion}; $\delta = 0.05\,\mathrm{m}$ in Eq.~\eqref{eq:huber}; and $L = 1.0\,\mathrm{m}$ and $R = 0.5\,\mathrm{m}$ in Eq.~\eqref{eq:gate}. 

Because \ac{sahlmap} defines all objectives purely in 3D space without embodiment-specific kinematics, the maps can be reused across diverse humanoid embodiments, with body geometry entering only when the motion sampling adapter guides trajectory sampling in the next section.

\subsection{Motion Sampling Adapter}
\label{sec:policy}

To leverage existing off-the-shelf whole-body motion trackers, we interface them with \ac{sahlmap} via a frozen kinematic latent motion prior that generates reference motions for the trackers. This prior is parameterized as a conditional variational autoencoder (CVAE) trained solely on motion trajectories to assure kinematically natural motions. Conditioned on the current proprioception, the decoder generates a reference motion segment from a sampled latent variable. Following standard CVAE training, the latent space is shaped into a standard Gaussian distribution $\mathcal{N}(0, I)$, where a zero latent yields a purely scene-agnostic nominal reference. We therefore train a motion sampling adapter that adapts latent sampling from this zero-latent default toward scene-aware motions conditioned on \ac{sahlmap}.

To plan a reference trajectory over $K$ planning steps spanning horizon $\Delta_K$, the adapter samples a sequence of $K$ latent variables $z = (z_1, \dots, z_K)$. Then the frozen motion prior sequentially generates $K$ motion segments conditioned on them, which are concatenated end-to-end into a reference motion over $\Delta_K$. The first segment conditions on the current proprioception, and each subsequent segment conditions on the terminal proprioception of its predecessor. The adapter samples latent sequences $z$ across multiple rounds to find one whose decoded reference attains the lowest objective cost under the \ac{sahlmap}.

\subsubsection{Map-Based Objective}
The objective cost is evaluated along the decoded reference motion by querying the maps at a fixed set of body-surface points at each frame $t$ (Fig.~\ref{fig:adapter}a). We define $\mathcal{P}_t$ as their 3D positions, $\mathcal{P}_t^{\mathrm{ft}} \subset \mathcal{P}_t$ as the points on the two feet, and $\mathcal{P}_t^{c_k} \subset \mathcal{P}_t$ as the points on the hand assigned to interaction surface $c_k$. This set is non-empty only after the gate $g^{c_k}$ opens and until that hand is within the contact tolerance of $c_k$.

We score the reference across four map-based terms: progress and containment from the guidance map, clearance from the repulsion map, and contact from the attraction map.

\textbf{Progress term.} Let $d_{\mathrm{gui}}$ denote the reduction in the guidance value averaged over $\mathcal{P}_t^{\mathrm{ft}}$ from the start to the final frame of the planning horizon. With guidance measured in units of length, a nominal speed $\bar{v}$ over horizon $\Delta_K$ sets an expected reduction of $\bar{v}\,\Delta_K$, and we define the progress penalty:
\begin{equation}
J_{\mathrm{prog}} = w_{\mathrm{p}}\big[\bar{v}\,\Delta_K - d_{\mathrm{gui}}\big]_{+}^{2}
\nonumber
\end{equation}
to penalize only shortfalls and prevent stalling without penalizing faster progress, where $[x]_{+} = \max(x, 0)$ and $w_{\mathrm{p}}$ is a weighting factor for the progress penalty.

\textbf{Containment term.} Because the guidance slope steepens near boundaries or obstacles, we penalize its excess above $1$ averaged across all body-surface points $y \in \mathcal{P}_t$ to keep the body within the allowed region (zero inside $\mathcal{W}$ and in open space, and positive near $\mathcal{S}$ outside $\mathcal{W}$):
\begin{equation}
\ell^{\mathrm{gui}}_{t} = \frac{1}{|\mathcal{P}_{t}|}\sum_{y\in\mathcal{P}_{t}}\Big(\frac{1}{F(y)} - 1\Big).
\nonumber
\end{equation}

\textbf{Clearance term.} To maintain safe clearance between the body and surfaces it should avoid, each body-surface point sums the repulsion maps of the surfaces not exempted for its role: obstacle repulsion $V_{\mathrm{rep}}^{\text{obs}}$ over all points $\mathcal{P}_t$, ground repulsion $V_{\mathrm{rep}}^{\mathrm{gnd}}$ over points outside the feet ($\mathcal{P}_t \setminus \mathcal{P}_t^{\mathrm{ft}}$), and each interaction-surface repulsion $V_{\mathrm{rep}}^{c_k}$ over points outside the assigned hand ($\mathcal{P}_t \setminus \mathcal{P}_t^{c_k}$):
\begin{equation}\label{eq:clearance}
\ell^{\mathrm{rep}}_{t}=\sum_{y\in\mathcal{P}_{t}}V_{\mathrm{rep}}^{\text{obs}}(y)+\sum_{y\in\mathcal{P}_{t}\!\setminus\!\mathcal{P}^{\mathrm{ft}}_{t}}V_{\mathrm{rep}}^{\mathrm{gnd}}(y)+\sum_{k}\sum_{y\in\mathcal{P}_{t}\!\setminus\!\mathcal{P}^{c_k}_{t}}V_{\mathrm{rep}}^{c_k}(y).
\end{equation}

\textbf{Contact term.} For each interaction surface $c_k$, it averages the corresponding attraction map over the points on the assigned hand and multiplies by the gate evaluated at the pelvis, evaluating to zero when $\mathcal{P}_t^{c_k}$ is empty:
\begin{equation}
\ell^{\mathrm{att}}_{t}=\sum_{k}g^{c_k}\big(V_{\mathrm{gui}}(p_{t})\big)\,\frac{1}{|\mathcal{P}^{c_k}_{t}|}\sum_{y\in\mathcal{P}^{c_k}_{t}}V_{\mathrm{att}}^{c_k}(y).
\nonumber
\end{equation}

\textbf{Regularization term.} The regularization term $J_{\mathrm{reg}}$ penalizes pelvis speed exceeding its upper bound, simultaneous flight of both feet, body-surface points dropping below the ground, and latent variables deviating from the typical range of the prior. 

\textbf{Full objective.} Combining these terms with weights defines the objective:
\begin{equation}
J(z) = J_{\mathrm{prog}} + \dfrac{1}{T_K}\sum_{t=1}^{T_K} \sum_{m} w_{m}\,\ell^{m}_{t} + J_{\mathrm{reg}},
\nonumber
\end{equation}
where $m \in \{\mathrm{gui}, \mathrm{rep}, \mathrm{att}\}$, and $T_K$ the number of frames in $\Delta_K$. Across embodiments $e$, the maps and objective weights remain fixed, whereas $\mathcal{P}_t$, the controller, and size-scaled speed and height parameters in $J$ are adapted accordingly.

\subsubsection{Multi-Round Sampling}

Before running multiple sampling rounds, the adapter forms an initial sampling distribution over $z$ to draw the first batch of candidates (referred to as latent initializations); without a learned predictor, this defaults to the map-agnostic prior (\emph{unguided prior sampling}). A lightweight network $q_\theta$ functions as the only trainable component of the adapter. It takes the robot proprioception together with map values and gradients queried along $\mathcal{P}_t$ of the nominal references as inputs, without observing $\mathcal{D}$ or raw scene geometry; and outputs a Gaussian mixture over latent sequences to propose multiple traversal modes simultaneously while leaving final candidate selection strictly according to $J$.

Starting from the initial distribution on the first round (Fig.~\ref{fig:adapter}b), each round draws a batch of candidates from the current distribution, decodes each into a reference motion to evaluate $J$, and discards any candidate whose body-surface points enter a surface they must avoid (paired as in Eq.~\eqref{eq:clearance}) as a hard check of criterion~(ii) in Eq.~\eqref{eq:problem} on the reference. At the end of each round, a single Gaussian's mean and variance are refitted from a fixed top fraction of that round's valid candidates with weights decaying exponentially with cost, shifting the mean toward low-cost candidates and setting the variance to their weighted spread so later rounds concentrate sampling around promising candidates. After a fixed number of rounds, the reference motion decoded from the lowest-cost valid candidate across all rounds is passed to the frozen controller's native interface, leaving dynamic feasibility to the controller.

\begin{figure}[t]
\centering
\includegraphics[width=\columnwidth]{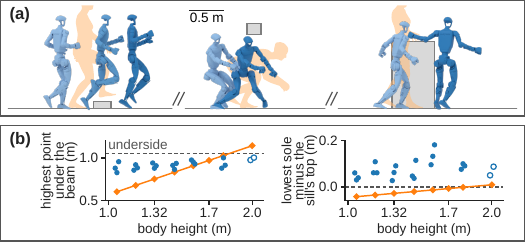}
\caption{Preliminary results in simulation. (a) A Unitree G1 tracked by SONIC (faint: the demonstrator). (b) Motions planned for G1 copies of different body heights (blue) versus the demonstrator's posture scaled to each height (orange).}
\label{fig:results}
\end{figure}

\subsection{Self-Supervised Adapter Training}

Without the learned predictor $q_\theta$, initial sampling relies on a map-agnostic prior and requires many candidates across rounds, yet no scene motion data of embodiment $e$ is available; we therefore train $q_\theta$ via self-supervised search-and-distillation with both the prior and controller frozen. Unlike inference-time multi-round sampling, training-time scoring evaluates $J$ on motions actually rolled out by the locomotion policy rather than on reference motions. On the \ac{sahlmap}s used for training, we execute candidates from map-guided multi-round sampling with the frozen controller in simulation and retain the lowest-cost rolled-out candidates as supervision targets. Let $\tilde{z}$ denote such a target, $o$ the corresponding input of $q_\theta$, and $J_{\mathrm{exec}}(\tilde{z})$ the value of $J$ on its rolled-out motion. $q_\theta$ is trained by minimizing the execution-weighted negative log-likelihood over collected pairs $(o, \tilde{z})$:
\begin{equation}
\mathcal{L}(\theta) = -\,\mathbb{E}_{(o,\,\tilde{z})}\big[\,\alpha(\tilde{z})\,\log q_{\theta}(\tilde{z}\mid o)\,\big],
\nonumber
\end{equation}
where the sample weight $\alpha(\tilde{z})$ assigns higher importance to targets with lower executed cost:
\begin{equation}
\alpha(\tilde{z}) = \exp\!\big(-(J_{\mathrm{exec}}(\tilde{z})-J_{\mathrm{exec}}^{\min})/T_{\mathrm{w}}\big),
\nonumber
\end{equation}
with $J_{\mathrm{exec}}^{\min}$ denoting the minimum executed cost in that sampling round, and $T_{\mathrm{w}}$ a weighting temperature.

At inference time, $q_\theta$ is expected to predict map-conditioned latent initializations that reduce the number of sampling candidates needed for task completion, while keeping motion naturalness and hard collision filtering intact through the frozen prior and $J$-based selection. Multi-round sampling refines these initializations under $J$ and selects a latent sequence $z$, the frozen prior decodes $z$ into a reference motion over $\Delta_K$, and the frozen controller tracks it (Fig.~\ref{fig:adapter}c). Execution follows a receding-horizon scheme: only the first motion segment, decoded from $z_1$, is executed before the adapter re-plans over a new horizon $\Delta_K$ from the updated proprioception. Since supervision comes from rolled-out controller execution on a given body, a single training run per embodiment--controller pair across training maps bridges any embodiment and whole-body controller with \ac{sahlmap}s to perform scene-aware locomotion tasks.

%% file: sections/4_experiments.tex
Preliminary simulation experiments on a Unitree G1 using the SONIC whole-body controller confirm that \ac{sahlmap} and the motion sampling adapter achieve promising task success in environments involving obstacles and contacts (Fig.~\ref{fig:results}a). Notably, the adapter discovers obstacle-avoidance motions distinct from the human demonstration. 

The functional forms and hyperparameters of the maps and the objective reported here are initial choices that remain to be tuned, and the learned predictor $q_\theta$ has not yet been trained on data collected by search-and-distillation; the preliminary results above therefore use unguided prior sampling.

Based on this initial validation, we formulate three testable hypotheses:
\begin{itemize}
\item \textbf{H1 (Scene-space objectives):} Under the same latent motion prior, \ac{sahlmap}'s 3D scene-space objectives achieve fewer collisions and higher contact accuracy than joint-level posture-matching objectives.
\item \textbf{H2 (Diverse embodiments):} Across diverse humanoid embodiments, a single demonstration's \ac{sahlmap} achieves higher task success than retargeting the demonstration to each embodiment.
\item \textbf{H3 (Adapter-only training):} Across distinct pretrained whole-body controllers, an adapter trained with a frozen prior and controller uses fewer inference sampling candidates to match the task success of unguided prior sampling.
\end{itemize}

Affirmative answers to H1--H3 would establish that scene-space value maps computed once from a single human demonstration, paired with a lightweight adapter, suffice to equip pretrained whole-body controllers with scene-aware locomotion across embodiments, without retargeting or controller retraining.

Negative answers would also remain informative: refuting H1 would show that joint-level postures carry scene-relevant information that the maps discard; refuting H2 would delimit the range of body proportions over which one demonstration's maps stay valid; and refuting H3 would indicate that map queries along the nominal continuation do not suffice to reduce the sampling candidates needed, leaving multi-round sampling from the prior as the working fallback.